\documentclass[10pt, conference]{IEEEtran}
\usepackage{algorithmicx}
\usepackage[ruled,vlined,linesnumbered]{algorithm2e}
\usepackage{cite}
\usepackage{hhline}
\usepackage{amsmath,mathtools}
\usepackage{amsfonts,amssymb}
\usepackage{mathrsfs}
\usepackage{caption}
\usepackage{multirow}
\usepackage{graphicx} 
\usepackage{float}
\usepackage{stfloats}
\usepackage{multirow}
\usepackage{geometry}
\usepackage{enumitem,color}
\usepackage{algpseudocode}
\begin{document}

\title{\huge \emph{NetVLA}: Networked Vision-Language-Action Models for Coordinated Multi-Robot Manipulation}

\author{
    \IEEEauthorblockN{
        Jiahe Cao, 
        Qiang Liu\\
        University of Nebraska-Lincoln\\
        jcao10@huskers.unl.edu, qiang.liu@unl.edu
        \vspace{-0.25in}
    }
}

\maketitle

\begin{abstract}
Coordinated manipulation among independently controlled robots requires shared task understanding and compatible action execution, under partial observations and evolving workspace dynamics.
However, independently executed VLA policies lack a shared reasoning basis for consistent team coordination, whereas centralized joint-action policies make local action updates dependent on varying robot–server communication delays.
In this paper, we propose \emph{NetVLA}, a new networked VLA model for temporally and spatially coordinated multi-robot manipulation.
The fundamental idea is to centralize team reasoning over a common scene representation on an edge server, while retaining robot-specific action generation in individual robots.
We design a persistent 3D scene that fuses partial observations across robots and time, while preserving useful spatial evidence and limiting stale information.
We adopt a shared reasoning backbone to produce common coordination information and robot-specific contexts, and develop local 3D action experts to generate individual action chunks.
Moreover, we design a three-stage training procedure with complementary losses to align shared reasoning with local action generation and promote task coordination through collaboration-phase supervision.
We evaluate \emph{NetVLA} in RoboFactory involving two to four robots, where results show that \emph{NetVLA} achieves 80.9\% mean success, exceeding $\pi_{0.5}$ by 17.7 percentage points.
\end{abstract}


\section{Introduction}
\label{sec:introduction}

Recent advances in vision-language-action (VLA) models have significantly expanded robots' capacity for language-conditioned manipulation by integrating pretrained visual and linguistic knowledge with action generation~\cite{openvla,pi05}.
By encoding visual observations and task instructions into multimodal tokens, VLA models exploit a pretrained reasoning backbone to derive task-conditioned representations, which are subsequently decoded into action chunks for individual robots~\cite{pi0,gr00t}.
Complex real-world manipulation tasks require multiple robots to collaborate by combining their complementary capabilities with coordinated execution of interdependent operations~\cite{robofactory,chorus}.
For example, collaborative assembly may involve a mobile manipulator transporting and stabilizing a component, while a stationary robot performs precision insertion, which requires compatible relative poses and coordinated transitions between positioning, assembly, and release.
However, it is challenging to achieve coordinated multi-robot collaboration, especially when individual robots have only partial and viewpoint-dependent observations of the evolving workspace.
As a result, these discrepancies in perceived scene states and task progress can complicate action coordination under coupled spatial and temporal constraints~\cite{gaudp,maap}.

To achieve multi-robot manipulation, state-of-the-art VLA systems can be generally categorized into the \emph{decentralized VLA approach} and the \emph{centralized VLA approach}.
The decentralized approach executes VLA policies locally and coordinates through observed teammate behavior~\cite{chorus} or explicit representation exchange~\cite{vlafabric}.
In contrast, the centralized VLA approach jointly predicts actions for all participating robots from aggregated team observations, which can be augmented with task instructions in MA-VLA~\cite{mavla} or a shared 3D Gaussian scene representation in GauDP~\cite{gaudp}.
However, decentralized VLA policies retain separate reasoning processes, while their coordination depends on the availability of teammate information inferred from partial observations or obtained through representation exchange~\cite{chorus,vlafabric}.
On the other hand, centralized VLA policies provide a unified basis for joint action prediction~\cite{mavla,gaudp}, but their deployment across networked robots relies on the tight closed loop of observation transmission and action delivery, which exposes action updates to varying communication delays.
Therefore, it is imperative to investigate a new VLA architecture, which can centralize team reasoning to provide a common coordination context, while retaining local action generation to incorporate fresh observations and state.

In this paper, we propose \emph{NetVLA}, a new networked vision-language-action model that enables temporally and spatially coordinated manipulation among independently controlled robots.
The core idea is to centralize the reasoning capability of all participating robots on an edge server, while providing common and robot-specific contexts for individualized action generation from local observations and physical states.
\emph{NetVLA} includes three key components: a persistent shared 3D scene, a shared reasoning backbone, and robot-specific action experts.
First, we design the persistent 3D scene to aggregate spatially aligned visual tokens across robots and time, filter unreliable observations, and suppress stale evidence through confidence decay and invalidation, which maintains shared spatial information under partial visibility and workspace dynamics.
Second, we centralize the pretrained reasoning backbone to process the shared scene and task instruction, which generates a common coordination state and robot-specific spatial contexts to guide individual actions.
Third, we adopt a local 3D action expert for each robot to combine these contexts with current visual features, robot-relative geometry, and proprioception, which translates shared reasoning into continuous action chunks while supporting heterogeneous robot embodiments.
With the unique architecture, \emph{NetVLA} enables local experts to regenerate actions from fresh observations and the latest available coordination context between server updates, without requiring every local action update to await network round trips.
Moreover, we develop a three-stage training procedure that aligns scene fusion, shared reasoning, and local action generation, by using complementary action prediction and collaboration-phase losses.

We evaluate \emph{NetVLA} in RoboFactory~\cite{robofactory} on eight collaborative manipulation tasks with two to four robots, under 150 demonstrations per task and wrist-camera settings.
Across 200 evaluation episodes per policy per task, \emph{NetVLA} achieves an average success rate of 80.9\%, which exceeds the strongest average baseline, $\pi_{0.5}$, by 17.7 percentage points.
In particular, on Pass Shoe, which requires coordinated handover under partial wrist observations, \emph{NetVLA} achieves 70.5\% success compared with 19.0\% for the strongest evaluated baseline.
We further examine the contributions of individual components through ablation studies and characterize communication requirements and inference costs.

The main contributions of this paper are as follows:
\begin{itemize}[leftmargin=1.2em,itemsep=2pt,topsep=2pt,parsep=0pt,partopsep=0pt]
    \item We propose \emph{NetVLA}, a new networked VLA model that enables centralized team reasoning with local action generation for temporally and spatially coordinated manipulation.

    \item We design persistent 3D scene memory with confidence-based retention and geometric invalidation, and develop three-stage training with complementary action and collaboration-phase supervision.

    \item We evaluate \emph{NetVLA} in RoboFactory, achieving significant improvement over $\pi_{0.5}$, with component ablations and system profiling.
\end{itemize}

\section{Related Work}
\label{related}


\textbf{VLAs and 3D Policies.}
VLA models integrate visual perception, language understanding, and action generation to perform robotic tasks specified by natural-language instructions.
To avoid token-by-token action decoding, recent VLA architectures use parallel prediction heads or continuous-action experts conditioned on vision-language representations.
OpenVLA-OFT~\cite{oft} predicts continuous action chunks in parallel from the final hidden states of a LLaMA backbone.
Models such as $\pi_0$~\cite{pi0}, $\pi_{0.5}$~\cite{pi05}, GR00T N1~\cite{gr00t}, and SmolVLA~\cite{smolvla} couple vision-language backbones with flow-matching action experts through attention mechanisms.
Complementary work incorporates explicit 3D geometry into manipulation policies.
Act3D~\cite{act3d}, 3D Diffuser Actor~\cite{3dda}, 3D FlowMatch Actor~\cite{3dfa}, SpatialVLA~\cite{spatialvla}, and GeomVLA~\cite{geomvla} lift image features into 3D space with using depth images and camera geometry.
DP3~\cite{dp3} and GeoVLA~\cite{geovla} encode point clouds to obtain geometric representations, while VistaVLA~\cite{vistavla} compresses 3D Gaussian representations into context tokens.
NetVLA builds on the same backbone\&expert VLA architectures and incorporates spatial representations by lifting image features into a unified 3D space to enable spatial manipulation.

\textbf{Multi-Robot Manipulation Policies.}
Existing learned approaches on multi-robot manipulation include joint policies and policies executed separately for each robot.
Joint policies process observations from multiple robots and predict their actions within one model.
MA-VLA~\cite{mavla} and Combo-MoE~\cite{mars} use vision-language backbones for joint multi-arm action generation, while MAAP+RAIL~\cite{maap} integrates wrist-camera observations and predicts role-conditioned action chunks for all arms.
Per-robot policies run a complete model on every robot.
In CHORUS~\cite{chorus}, each robot runs an independent VLA that takes in local observations and a robot identity prompt without explicit inter-robot communication at inference, while VLA-Fabric~\cite{vlafabric} lets complete per-arm VLAs exchange internal representations during action generation.
In all of them, perception and reasoning are repeated on every robot, and robots may exchange latent states rather than a view or representation of the scene.
NetVLA combines shared vision-language reasoning with per-robot action generation.
A single language backbone processes the team's scene and task instruction, while each robot's action expert generates actions using the resulting coordination state, robot-specific context, local observations, and proprioception.

\textbf{Persistent Scene Memory.}
To enhance performance on long-horizon tasks, a memory mechanism is adopted in VLAs.
Early works incorporate temporal context by conditioning action prediction on a recent history of visual observations, as in RT-1~\cite{rt1}, GR-1~\cite{gr1}, and Octo~\cite{octo}.
These methods retain temporal context through observation sequences without explicitly maintaining a persistent 3D scene representation.

Current works explicitly maintain a temporal-spatial memory by fusing perception context from history.
AtlasVLA~\cite{atlasvla} lifts wrist observations with estimated depth into a voxel-based space, updates perception context via confidence-weighted averaging, and forgets through a temporal sliding window.
GaussMemory~\cite{gaussmemory} maintains a 3D Gaussian memory from fixed multi-view cameras and updates, inserts, or prunes Gaussians, and MemoryVLA~\cite{memoryvla} stores past perceptual and cognitive tokens of a VLA in a memory bank.
Shared memories across robots exist at the planning level, where RoboOS-NeXT~\cite{roboosnext} maintains a scene graph and an event history that an LLM queries to decompose and allocate tasks while each robot's skills run on their own.
Cooperative perception methods such as V2X-ViT~\cite{v2xvit} and Where2comm~\cite{where2comm} fuse observations from several agents with attention, but for detection rather than for a manipulation policy.
The persistent scene of NetVLA is written by all robots and read by the manipulation policy at the control rate, and it forgets a moved object from geometric evidence, the free space in a robot's depth image, and the path of its gripper, rather than from time or learned matching alone.

\section{System Overview}
\label{method}

\textbf{Problem Formulation.}
We consider $N$ independently controlled robot arms collaborating on a task specified by a language instruction $\ell$ in a shared workspace with world frame $\mathcal{W}$, under known transformations between the camera, robot, and world coordinate frames.
At each decision step, robot $i$ acquires its local RGB-D observation $O_i=(I_i,D_i)$ and proprioceptive state $q_i$, comprising the end-effector pose and gripper state, where $\mathbf{O}=(O_1,\ldots,O_N)$ and $\mathbf{q}=(q_1,\ldots,q_N)$ denotes the corresponding team observations and states.
Each robot predicts an action chunk $A_i$ containing a sequence of end-effector pose targets and gripper commands, and thus the team output is $\mathbf{A}=(A_1,\ldots,A_N)$.
Since collaborative actions are spatially and temporally interdependent, a robot may require information about object configurations or teammate actions that lies outside its current field of view or is available only from earlier observations.
We denote by $\mathcal{M}$ the shared scene memory combining current and retained team observations, and aim to learn a policy that conditions coordinated action generation on this memory, the current observations and proprioceptive states, and the task instruction:
\begin{equation}
    \mathbf{A}\sim\pi(\cdot\mid\mathbf{O},\mathbf{q},\mathcal{M},\ell).
    \label{eq:problem_policy}
\end{equation}

\begin{figure*}[t]
  \centering
  \includegraphics[width=\textwidth]{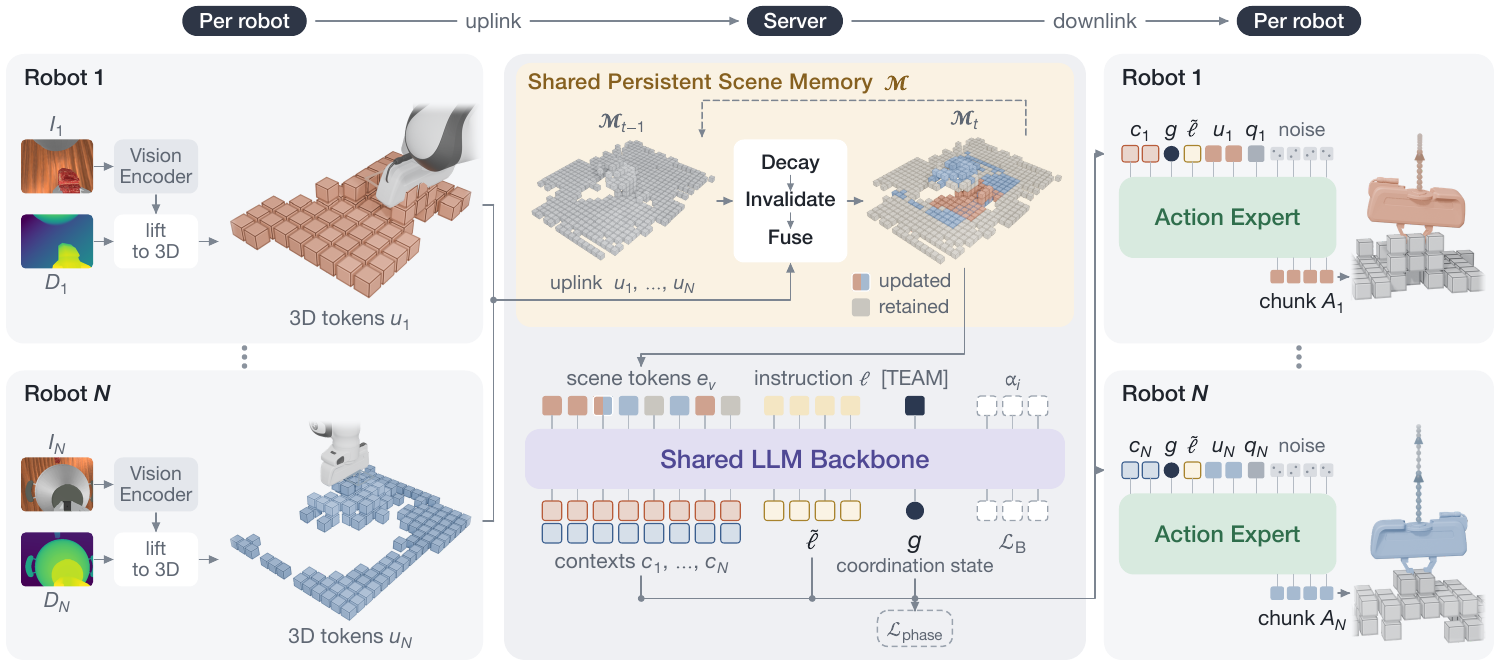}
  \caption{Overview of NetVLA. Each robot uploads 3D tokens to the edge server, which returns a coordination state and a per-robot context. Orange and blue mark data from Robot~1 and Robot~$N$, and dashed elements are used only during training.}
  \label{fig:arch}
\end{figure*}


\textbf{Overview.}
\emph{NetVLA} adopts a robot-edge architecture that centralizes the reasoning capability of all participating robots on an edge server, while retaining visual encoding and individualized action generation on each robot (Fig.~\ref{fig:arch}).
First, we build and maintain a persistent 3D scene that integrates spatially aligned visual tokens across robots and time, including several mechanisms to select reliable observations and suppress stale evidence as the workspace evolves.
This design preserves complementary spatial information beyond individual robots' current partial views, which provides a common perceptual basis for coordinated manipulation.
Second, we use a shared reasoning backbone to process the scene representation and task instruction once per team update, which generates common coordination state and contexts, as well as robot-specific spatial contexts.
Third, we develop a local 3D action expert on each robot with shared learned parameters, which combines these contexts with current visual features, robot-relative geometry, and proprioception to generate continuous action chunks.
Therefore, \emph{NetVLA} can coordinate spatially interdependent actions and task transitions across robots, while preserving individualized motion generation conditioned on each robot’s local geometry, under varying network delays.

Specifically, we describe the workflow of \emph{NetVLA} as follows.
At each policy update, robot $i$ converts its RGB-D observation $O_i$ into spatial tokens $u_i$ and uploads these tokens together with the depth observations and gripper-motion information required for scene maintenance.
The server aligns the received tokens in $\mathcal{W}$ and updates $\mathcal{M}$ by decaying retained confidence, invalidating stale evidence using current depth and gripper motion, and fusing the remaining memory with new observations (Sec.~\ref{sec:scene}).
Then, the reasoning backbone processes $\mathcal{M}$ and $\ell$ to produce a common team coordination state $g$, robot-specific scene contexts $\mathbf{c}=(c_1,\ldots,c_N)$, and an instruction-token context $\tilde{\ell}$ (Sec.~\ref{sec:vlm}):
\begin{equation}
    (g,\mathbf{c},\tilde{\ell})=B(\mathcal{M},\ell).
\end{equation}
In particular, each robot receives the common contexts $g$ and $\tilde{\ell}$ together with its own $c_i$, and generates $A_i$ from these contexts, $u_i$, and $q_i$ using a local expert whose parameters $\phi$ are shared across robots, which achieves a team policy that factorizes conditional on the shared information (Sec.~\ref{sec:action}):
\begin{equation}
    \begin{aligned}
        &\pi(\mathbf{A}\mid\mathbf{O},\mathbf{q},\mathcal{M},\ell)\\
        &\quad=\prod_{i=1}^{N}
        \pi_{\phi}\bigl(A_i\mid u_i,q_i,g,c_i,\tilde{\ell}\bigr).
    \end{aligned}
    \label{eq:team_policy}
\end{equation}
After the robots execute their actions, updated observations refresh the shared scene, and the reasoning backbone and local action experts generate the next action chunks.
Note that, we learn these components through fusion pretraining, backbone alignment, and joint optimization, with auxiliary collaboration-phase supervision applied during joint training to encourage $g$ to encode collaboration progress and action readiness (Sec.~\ref{sec:training}).

\section{Shared Persistent 3D Scene}
\label{sec:scene}
\label{sec:fusion}

We construct a shared persistent 3D scene that associates observations from all participating robots in a common spatial reference, which provides the shared reasoning backbone with complementary scene information beyond individual robots' current views.
The design combines persistent retention of reliable observations with learned spatial fusion, where confidence decay and geometric invalidation limit the influence of historical evidence that no longer describes the evolving workspace.
We distinguish the raw observation store $\mathcal{H}_t$ from the fused scene representation $\mathcal{M}_t$ supplied to the backbone at update $t$, which separates observation retention from learned feature aggregation.

\textbf{3D Spatial Tokens.}
We extract patch features with the frozen DINOv2 and SigLIP vision encoder adopted from OpenVLA-OFT~\cite{oft}.
For robot $i$, let $f_{i,j}=E(I_i)_j$ denote the visual feature corresponding to image region $\Omega_{i,j}$.
Following depth-based 3D policies~\cite{act3d,3dda,3dfa,geomvla}, we associate each feature with geometric attributes derived from the depth image $D_i$, camera intrinsics $K_i$, and camera-to-base transform $T_i$:
\begin{equation}
(x_{i,j},r_{i,j},\kappa_{i,j})
=\mathrm{Lift}(D_i,\Omega_{i,j},K_i,T_i).
\label{eq:lift}
\end{equation}
Here, $x_{i,j}$ is the backprojected patch-center position, $r_{i,j}$ is its Pl\"ucker viewing-ray descriptor in the same robot base frame, and $\kappa_{i,j}$ measures positional confidence.
We estimate this confidence from the valid-pixel fraction and depth variance within $\Omega_{i,j}$, which assigns lower reliability to geometric estimates with insufficient depth support or mixed foreground and background depths (Appendix~\ref{app:impl}).
The spatial token retains the original visual feature together with its geometric attributes:
\begin{equation}
u_{i,j}=(f_{i,j},x_{i,j},r_{i,j},\kappa_{i,j}).
\label{eq:spatial_token}
\end{equation}
The local collection $u_i=\{u_{i,j}\}_j$ supplies robot-specific visual and geometric evidence to the action expert.
For shared scene construction in the full model, calibrated robot-to-world transformations express positions, viewing rays, and camera centers in the common world frame.

\textbf{Persistent Observation Retention.}
The server partitions the world frame into fixed $4$\,cm voxels and maintains at most one raw observation record per voxel in $\mathcal{H}_t$.
Each record contains the original visual feature, world-frame position, initial confidence, capture timestamp, and observing camera center.
Before admitting an incoming message's observations, the server invalidates older records according to its depth evidence and the robot's recent gripper motion.
An observation with confidence $\kappa\geq0.5$ replaces the record in its voxel if that record is not newer than the observation.
This admission rule preserves reliable spatial evidence for subsequent updates, while fusion outputs are not written back into the store.

At update $t$, let $\mathcal{O}_t$ collect the valid spatial tokens from each robot's latest observation.
Historical retrieval considers only valid retained records whose voxels contain no token in $\mathcal{O}_t$, which gives current observations precedence over historical evidence within the same spatial region.
For a record whose age is $a$ seconds since capture, we compute its retrieval confidence as
\begin{equation}
\kappa(a)=\kappa_0 2^{-a/h_m},
\end{equation}
where $\kappa_0$ is its stored initial confidence and $h_m=5$\,s is the confidence half-life.
The decay is evaluated from $\kappa_0$ at each retrieval, and records with decayed confidence below $0.1$ are excluded.
We select at most $B_m$ eligible records with the highest decayed confidence to construct the historical observation collection $\mathcal{R}_t$.
The admission threshold applies only to persistent storage, so a valid current token with confidence below $0.5$ still enters $\mathcal{O}_t$ and suppresses historical retrieval from its voxel without replacing the stored record.
Thus, $B_m$ bounds the historical contribution to an update, rather than the complete fused scene or the underlying record store.

\textbf{Geometric Invalidation.}
Confidence decay alone cannot promptly eliminate stale geometry after manipulation changes the scene.
For example, lifting an object may expose the background while leaving a high-confidence record at the object's former position.
We therefore apply depth- and motion-based invalidation to older records before admitting each message's observations, which removes contradicted or potentially displaced spatial evidence without waiting for confidence decay.
Each message associates its spatial tokens, downsampled depth image, camera geometry, and gripper position with the same capture time.

Depth-based invalidation clears a record when its point projects into the depth image and every depth in the surrounding $3\times3$ window is valid and exceeds the point's camera-frame depth by more than $3$\,cm.
This test identifies observed free space without invalidating a surface merely because a nearer object occludes it.
Motion-based invalidation clears records within $10$\,cm of the segment between the robot's consecutive observed gripper positions, which conservatively identifies regions whose contents may have been displaced outside the current views.
At the first observation, this proximity test uses the current gripper position.

\textbf{Scene Token Fusion.}
After memory maintenance and historical retrieval, we construct the shared scene through one learned fusion pass:
\begin{equation}
\mathcal{M}_t=\mathrm{Fuse}\bigl(\mathcal{O}_t\cup\mathcal{R}_t\bigr).
\end{equation}
Because historical retrieval excludes currently observed voxels, each fused voxel contains either current observations or one retrieved historical record.
For voxel $v$, let $\mathcal{J}_v$ index its input observations, each of which supplies a visual feature $f_j$, position $x_j$, viewing-ray descriptor $r_j$, confidence $\kappa_j$, source identity, and observation age $a_j$.
Current observations retain their robot source identities, while retrieved records use a dedicated memory-source identity and carry their decayed confidence and age.
The historical viewing ray is reconstructed from the stored point and camera center in the world frame.

We construct $b_j=\mathcal{P}_f(f_j)+m_j$, where $\mathcal{P}_f$ projects the visual feature and $m_j$ sums learned embeddings of source identity, viewing ray, confidence, and age.
A learned scalar score $s(b_j)$ determines the normalized weight $w_j=\operatorname{softmax}_{j\in\mathcal{J}_v}\bigl(s(b_j)\bigr)$.
The fused feature combines a weighted average of the original visual features with a learned residual that incorporates observation metadata:
\begin{equation}
\begin{aligned}
\Delta f_v &= R\left(\sum_{j\in\mathcal{J}_v}
w_j[\mathcal{P}_f(f_j)+m_j]\right),\\
f_v &= \sum_{j\in\mathcal{J}_v}w_jf_j+\Delta f_v.
\end{aligned}
\end{equation}
Here, the residual MLP $R$ maps the aggregated embedding to the original visual-feature dimension.
The complete scene token is $f_v^*=(f_v,x_v,r_v,\kappa_v,a_v,n_v,\mathbf{s}_v)$, where $x_v$ is the confidence-weighted center and $r_v$ is the weighted average of the input ray descriptors under $w_j$.
The confidence $\kappa_v$ and age $a_v$ are the maximum confidence and minimum age of the contributing observations, respectively.
The count $n_v$ records distinct source identities within the current fusion pass, and $\mathbf{s}_v=(s_{1,v},\ldots,s_{N,v})$ identifies robots that contributed current observations.
A historical-only voxel therefore has $n_v=1$ and $\mathbf{s}_v=\mathbf{0}$, because source provenance is not accumulated across updates.
We write $\mathcal{M}=\{f_v^*\mid v\in\mathcal{V}\}$ when the update index is omitted, where $\mathcal{V}$ indexes the fused scene voxels.
Viewing rays influence the learned fusion weights and residual, while the final backbone and local action experts do not consume the aggregate ray $r_v$.
The auxiliary expert used for fusion pretraining consumes this descriptor, as detailed in Sec.~\ref{sec:training}.

\section{Shared LLM Backbone Reasoning}
\label{sec:vlm}
\label{sec:teamstate}

The participating robots collaborate on a common instructed task, whereas their individual actions depend on different local observations and physical configurations.
We centralize the LLM backbone $B$ on the edge server to process the shared scene representation $\mathcal{M}$ and task instruction $\ell$ once per team update, which provides a common basis for task interpretation and action coordination.
We initialize the backbone from OpenVLA-OFT~\cite{oft} and use bidirectional attention over the instruction prompt, scene embeddings $e$, a learned \texttt{[TEAM]} token, and one learned action slot per robot:
\begin{equation}
\begin{aligned}
h_{final}=B\bigl(&\ell,e,\texttt{[TEAM]}, &\texttt{[ACT]}_1,\ldots,\texttt{[ACT]}_N\bigr).
\end{aligned}
\end{equation}
Here, $h_{final}$ denotes the final-layer token states, and $\texttt{[ACT]}_i$ denotes the action slot assigned to robot $i$.
The action slots support direct action supervision during training and remain in the inference sequence, where they participate in the same bidirectional attention as the scene, instruction, and team tokens.
Readouts produce the common coordination state $g$, robot-specific spatial contexts $c_i$, and shared instruction-context sequence $\tilde{\ell}$, which connect team reasoning with individualized local action generation.

\textbf{Scene Token Embeddings.}
Visual similarity alone does not distinguish scene observations with different spatial locations, ages, or positional reliability.
We therefore augment each fused visual feature with geometric and observation metadata so that the shared backbone can interpret scene content together with the spatial and temporal attributes of its supporting evidence.
For each scene token $f_v^*\in\mathcal{M}$ with visual feature $f_v$, we construct
\begin{equation}
e_v=\mathcal{P}(f_v)+\phi_{\mathrm{pos}}(x_v)
+\phi_{\mathrm{meta}}(n_v,a_v,\kappa_v).
\end{equation}
The projector $\mathcal{P}$ is initialized from OpenVLA-OFT and fine-tuned to map fused features into the backbone embedding space.
The Fourier positional embedding $\phi_{\mathrm{pos}}$ encodes the world-frame position $x_v$, while $\phi_{\mathrm{meta}}$ combines embeddings of source count $n_v$, observation age $a_v$, and confidence $\kappa_v$.
The sequence of $e_v$ forms the shared scene input $e$, where the metadata retains the definitions in Sec.~\ref{sec:scene} and does not accumulate source identities across updates.

\textbf{Robot-Specific Spatial Contexts.}
Although the robots share the same scene representation, each local expert requires spatial contexts that reflect its robot identity and align with its own geometric observations.
Let $h_v$ denote the final-layer state at scene position $v$ after the shared readout LayerNorm, and let $e_i$ denote the learned embedding of robot $i$.
A shared MLP with output LayerNorm produces the $256$-dimensional context feature
\begin{equation}
c_{i,v}=\mathrm{MLP}_c([h_v,e_i]).
\end{equation}
We transform the associated world position $x_v$ into $x_v^{(i)}$ in robot $i$'s base frame and retain the observation metadata to construct
\begin{equation}
c_i=\{(c_{i,v},x_v^{(i)},n_v,a_v,\kappa_v,s_{i,v})\}_{v\in\mathcal{V}}.
\end{equation}
Here, $s_{i,v}$ indicates whether robot $i$ contributed a current observation to voxel $v$, rather than whether that robot observed the region at any earlier time.
Each robot receives one context token per fused scene voxel, which preserves access to shared spatial evidence while placing its positions in the same coordinate frame as the local tokens $u_i$.
The robot embeddings and action slots are defined for the team size associated with the trained model.

\textbf{Common Coordination and Instruction Contexts.}
The learned \texttt{[TEAM]} token aggregates information from the instruction, scene, and action-slot tokens through bidirectional attention.
Its final hidden state passes through the shared readout LayerNorm, a linear projection, and output LayerNorm to produce the $256$-dimensional coordination state $g$.
We provide the same $g$ to every robot so that individual action experts receive a common representation of the team's collaboration state.
During joint training, an auxiliary head predicts command-derived collaboration-phase labels from $g$ (Sec.~\ref{sec:training}), which encourages this representation to encode task progress and action readiness.

The instruction context $\tilde{\ell}$ is obtained from the final hidden states at the prompt-token positions through the shared readout LayerNorm and a separate linear projection with output LayerNorm.
This readout preserves one $256$-dimensional vector per prompt token without pooling, and the resulting sequence is supplied to every robot.
Because prompt tokens attend to the scene and other backbone tokens, $\tilde{\ell}$ represents the task instruction conditioned on the current shared scene and is recomputed at each team update.
At inference, the coordination and instruction contexts guide local action generation together with $c_i$, while the auxiliary prediction-head outputs are unused.

\section{Per-Robot 3D Action Expert}
\label{sec:action}

The per-robot action expert translates shared task and coordination contexts into individualized actions that depend on the robot's local observations and physical state.
We adopt a 3D FlowMatch Actor-based expert~\cite{3dfa}, whose spatial attention incorporates geometric relationships between trajectory queries and scene tokens.
Each robot executes a local instance with shared parameters $\phi$ and predicts a pose chunk $A_i$ together with a gripper-command chunk $\hat{g}_i$.
We denote the complete predicted action chunk by $\bar{A}_i=(A_i,\hat{g}_i)$:
\begin{equation}
\bar{A}_i\sim\pi_{\phi}\bigl(\cdot\mid u_i,q_i,g,c_i,\tilde{\ell}\bigr).
\end{equation}
Although the expert parameters are shared, the local tokens $u_i$, proprioceptive state $q_i$, and recipient-specific spatial contexts $c_i$ determine each robot's individual output.

\textbf{Spatial and Coordination Conditioning.}
The local spatial tokens $u_i$ describe the robot's current view, while $c_i$ supplies task-conditioned scene information acquired across robots and time.
Separate linear projections map their visual and context features into a common feature width, and the corresponding positions are expressed in the robot's base frame for 3D rotary attention.
Local features receive viewing-ray embeddings, while shared context features receive embeddings of age, confidence, source count, and visibility.
The shared contexts do not include the aggregate viewing ray $r_v$, whose influence on the final model is mediated through scene fusion.

A shared context token is marked as seen if $s_{i,v}=1$ or, for a valid projection with depth support, its camera-frame depth is at most $3$\,cm beyond the median valid depth in a $5\times5$ window of the current depth image.
Otherwise, it is marked as occluded if it lies farther behind that measurement, and out of view if its projection or depth support is unavailable.
This visibility information distinguishes locally observed scene evidence from shared evidence that the robot cannot currently observe.

The noisy trajectory queries first cross-attend to the projected common state $g$ and instruction contexts $\tilde{\ell}$, and subsequently attend to the local and shared spatial tokens.
Self-attention then jointly processes the trajectory and scene representations, which allows action prediction to incorporate both task-conditioned coordination information and robot-relative geometry.
The flow time and proprioceptive state $q_i$ condition the denoiser through adaptive layer normalization.
Here, $q_i$ contains the base-frame end-effector position and 6D rotation representation together with the gripper opening in $[0,1]$.
An additional context-age embedding enters the same conditioning path, with its input fixed to zero during training and the reported synchronous evaluation.

\textbf{Action Representation and Execution.}
Conditioned on these inputs, the expert transforms Gaussian noise into a $16$-step pose chunk through a learned flow-matching velocity field (Sec.~\ref{sec:training}).
For each step, we express the displacement from the capture-time end-effector position in base-frame axes and normalize this displacement by $0.1$\,m.
The rotation uses a 6D encoding of the relative orientation in the capture-time tool frame, so all steps share one pose anchor rather than incremental anchors from preceding predictions.
Thus, $A_i\in\mathbb{R}^{16\times9}$ contains only pose quantities, while the tanh output $\hat{g}_i\in[-1,1]^{16}$ predicts continuous gripper commands outside the flow state.
At inference, five uniform Euler steps integrate the velocity from flow time $1$ to $0$, and the final denoiser evaluation at flow time $0.2$ supplies the gripper predictions.

In the reported simulation experiments, predicted poses are decoded into absolute end-effector targets, and each robot executes the first eight actions at $20$\,Hz before the next policy update.
Gripper commands below $-0.8$ or above $0.8$ are set to $-1$ or $1$, respectively, while intermediate values are retained.
The execution controller holds the current pose when the first eight predictions satisfy both a displacement threshold of $5$\,mm and a gripper-command change threshold of $0.2$ relative to the last executed command.
Each new chunk uses a fresh backbone response for the corresponding observations, and simulation pauses during inference.
The shared scene may contain historical observations, but this temporal memory does not imply that the expert regenerates action chunks between backbone updates.

\section{Loss Design and Training}
\label{sec:training}

We train NetVLA in three stages using recorded demonstrations from RoboFactory's task planner, which provide RGB-D observations, measured and target joint positions, gripper commands, and robot-to-world transformations.
We obtain the current end-effector poses and demonstrated pose targets through forward kinematics of the measured joints and recorded joint commands, respectively.
The vision encoder and pretrained language-model base weights remain frozen, while LoRA adapts the language backbone in Stages~2 and~3.
Fusion pretraining first learns action-relevant spatial representations, backbone alignment then introduces direct action supervision on shared reasoning, and joint training optimizes local action generation together with its scene and coordination contexts.

For Stages~2 and~3, historical observations are precomputed through per-episode replay of the memory rules in Sec.~\ref{sec:scene}.
In simulation, replay proceeds every eight control steps, and each sampled training instant retrieves records captured at least eight steps earlier after current-observation invalidation, confidence decay, and historical selection.
Memory resets per episode, and no observation from a future timestep enters the conditioning data.
Gradients reach scene fusion through the observations selected at the sampled instant, but do not propagate through earlier raw-record updates.

\textbf{Action Objective.}
Expert action learning combines flow matching for the pose chunk with regression of continuous gripper commands.
For robot $i$ with demonstrated pose chunk $A_i^{\star}$ and gripper-command chunk $g_i^{\star}$, we independently sample $A_i^0\sim\mathcal{N}(0,I)$ and $\tau=\sigma(\xi)$ with $\xi\sim\mathcal{N}(0,1.5^2)$ to construct
\begin{equation}
A_i^{\tau}=(1-\tau)A_i^{\star}+\tau A_i^0,
\end{equation}
where $\sigma$ denotes the logistic sigmoid.
The expert predicts $v_{\phi}(A_i^{\tau},\tau\mid\cdot)$ with target velocity $A_i^0-A_i^{\star}$, which is consistent with inference integration from $\tau=1$ to $0$.
For a pose-error tensor $Z$, we define
\begin{equation}
\|Z\|_{1,w}=30\,\operatorname{mean}|Z_{\mathrm{pos}}|
+10\,\operatorname{mean}|Z_{\mathrm{rot}}|,
\end{equation}
where the means cover the $16$-step horizon and the corresponding three position or six rotation dimensions.
The action objective is
\begin{equation}
\begin{aligned}
\mathcal{L}_{\mathrm{act}}
&=\frac{1}{N}\sum_{i=1}^{N}\mathbb{E}_i\Bigl[
\bigl\|v_{\phi}(A_i^{\tau},\tau\mid\cdot)\\
&\qquad\qquad -(A_i^0-A_i^{\star})\bigr\|_{1,w}\Bigr]
+\mathcal{L}_{\mathrm{grip}},\\
\mathcal{L}_{\mathrm{grip}}
&=\frac{1}{N}\sum_{i=1}^{N}\mathbb{E}_i\Bigl[
\ell_{\mathrm{H}}(\hat{g}_i-g_i^{\star})\Bigr].
\end{aligned}
\end{equation}
Here, $\mathbb{E}_i$ averages retained samples for robot $i$ together with the sampled flow noise and time, and $\ell_{\mathrm{H}}$ denotes smooth $L_1$ loss averaged over the gripper chunk.
The prediction $\hat{g}_i$ is the tanh-transformed output from the same denoiser evaluation, and $g_i^{\star}$ is clipped to $[-1,1]$.
These gripper quantities are distinct from the common coordination state $g$.
Per-robot target masks select the retained samples before the robot-wise means are computed, and a robot without a retained sample contributes zero to the batch objective.
The timestep-selection rules are specified in Appendix~\ref{app:training}, and targets beyond an episode's end repeat its final target rather than being masked.

\textbf{Stage 1: Fusion Pretraining.}
We first train scene fusion with a randomly initialized auxiliary expert $\pi_{\psi}$ so that the fused visual features preserve information required for manipulation before introducing the language backbone.
For each sampled robot, the auxiliary expert receives its local spatial tokens and proprioception, the fused current observations of all robots, and learned task and no-context tokens in place of backbone conditioning.
This stage uses neither historical memory nor language-backbone outputs.
Voxel associations follow the common world-frame partition, while the geometric quantities supplied to fusion and the auxiliary expert are expressed in the recipient robot's base frame.
The auxiliary expert also consumes the aggregate viewing-ray descriptor, which is omitted from the final expert's shared-context inputs.
Its voxel visibility tag is selected as the most visible among the contributing observations, rather than recomputed through the final expert's projection rule.
We jointly optimize fusion and $\pi_{\psi}$ using the same weighted pose and gripper terms as above, with an unweighted mean over sampled robot examples.
Only the learned fusion parameters are transferred to Stage~2, while the auxiliary expert and its task-conditioning tokens are discarded.

\textbf{Stage 2: Backbone Alignment.}
We next align the fused scene representation with the pretrained backbone through direct action prediction, which supplies action supervision before the final expert learns to use the shared readouts.
Following the parallel prediction approach of OpenVLA-OFT~\cite{oft}, a shared prediction head decodes each learned action slot $\texttt{[ACT]}_i$ into a pose chunk $\hat{A}_i$ and a separate tanh gripper prediction $\hat{g}_i^{\mathrm{B}}$.
The alignment objective is
\begin{equation}
\begin{aligned}
\mathcal{L}_{\mathrm{B}}=\mathbb{E}_{\mathrm{valid}}\Bigl[
\|\hat{A}_i-A_i^{\star}\|_{1,w} +\ell_{\mathrm{H}}(\hat{g}_i^{\mathrm{B}}-g_i^{\star})\Bigr],
\end{aligned}
\label{eq:backbone_loss}
\end{equation}
where $\mathbb{E}_{\mathrm{valid}}$ averages all retained sample--robot pairs in the batch.
This reduction differs from $\mathcal{L}_{\mathrm{act}}$, which first averages retained samples within each robot and then averages across robots.
The alignment loss updates scene fusion, the pretrained projector, LoRA parameters, scene embeddings, the \texttt{[TEAM]} token, action slots, the shared readout LayerNorm, and the direct-action head.
The final expert remains frozen at its random initialization, while the output readouts that produce $g$, $c_i$, and $\tilde{\ell}$, the robot embeddings $e_i$, and the phase head receive no gradient from this objective.

\textbf{Stage 3: Joint Training.}
We train the final expert $\pi_{\phi}$ from its random initialization and jointly optimize the trainable scene and backbone modules, robot embeddings, and context readouts through expert action supervision.
The auxiliary objective $\mathcal{L}_{\mathrm{B}}$ remains active so that direct action prediction continues to constrain the shared representations while the final expert learns to use their contexts.
We additionally supervise the common coordination state $g$ through an auxiliary head that predicts three binary collaboration-phase labels for every robot from recorded commands and end-effector targets.

For robot $i$, \texttt{close} indicates whether any teammate currently has a negative gripper command.
In the simulation demonstrations, \texttt{release} becomes active at any teammate's first nonnegative gripper command after its first negative command and remains active for the rest of the episode.
The label \texttt{go} indicates whether any of robot $i$'s next $16$ control-step transitions changes its commanded position by more than $1$\,mm or its gripper command by more than $0.05$.
These labels provide command-derived supervision for collaboration progress and action readiness, without asserting verified grasp or object-release outcomes.
We compute $\mathcal{L}_{\mathrm{phase}}$ as binary cross-entropy on the predicted logits, which is averaged over team samples, robots, and the three labels without the action-target mask.

Hence, we design the joint objective to combine expert action learning with complementary backbone alignment and collaboration-phase supervision:
\begin{equation}
\mathcal{L}=\mathcal{L}_{\mathrm{act}}
+\lambda_e\mathcal{L}_{\mathrm{B}}
+\lambda_p\mathcal{L}_{\mathrm{phase}},
\label{eq:joint_loss}
\end{equation}
where $\lambda_e=0.3$ and $\lambda_p=0.1$ weight the two auxiliary objectives.
Each stage starts with a fresh AdamW optimizer and learning-rate schedule, with the remaining configurations specified in Appendix~\ref{app:training}.
At inference, the local experts generate the executed actions from the shared contexts and their own observations, while the direct-action and phase-head predictions are unused.
The learned action slots remain in the backbone sequence and continue to participate in shared reasoning.

\section{Evaluations}
\label{sec:experiments}

We evaluate \emph{NetVLA} on eight collaborative manipulation tasks with two to four robots in simulation.
We compare task performance against centralized baselines and conduct ablation studies to assess the contributions of persistent scene memory, collaboration-phase supervision, and backbone alignment.
We further characterize communication requirements and component inference latency and evaluate multi-task training to examine the performance of a single policy across multiple trained tasks.

\subsection{Experimental Setup}
\label{sec:exp_setup}

\begin{figure*}[!t]
\centering
\newcommand{\taskimg}[2]{\parbox[t]{0.12\textwidth}{\centering\includegraphics[width=\linewidth]{#1}\\[1pt]\scriptsize #2}}
\taskimg{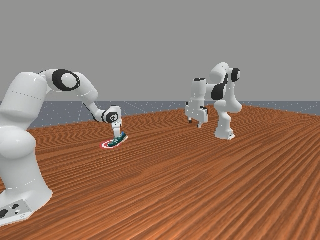}{Pass Shoe}\hfill
\taskimg{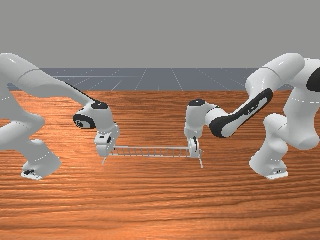}{Lift Barrier}\hfill
\taskimg{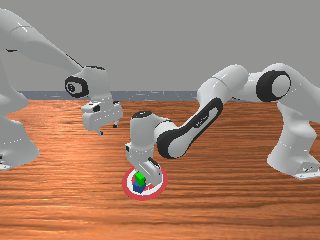}{Two Robots Stack Cube}\hfill
\taskimg{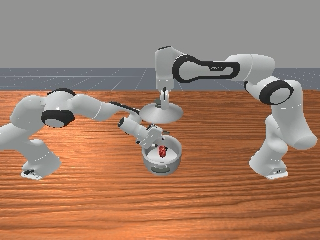}{Place Food}\hfill
\taskimg{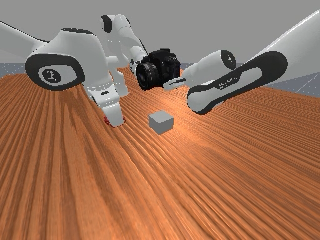}{Camera Alignment}\hfill
\taskimg{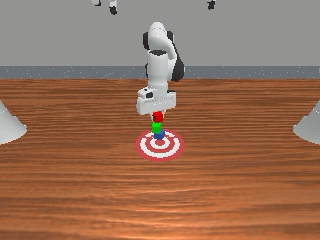}{Three Robots Stack Cube}\hfill
\taskimg{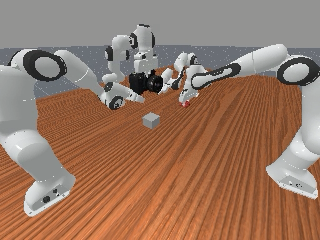}{Take Photo}\hfill
\taskimg{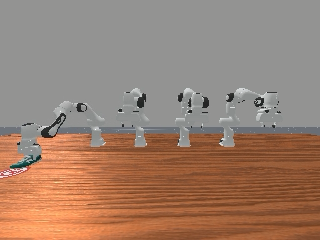}{Long Pipeline Delivery}%
\caption{Eight collaborative manipulation tasks from RoboFactory, ordered from left to right as four two-arm tasks, two three-arm tasks, and two four-arm tasks. Each panel presents an external view of the workspace, while all policies receive visual observations from wrist-mounted cameras.}
\label{fig:robofactory}
\end{figure*}

\begin{figure}[!t]
  \centering
  \includegraphics[width=3.48in]{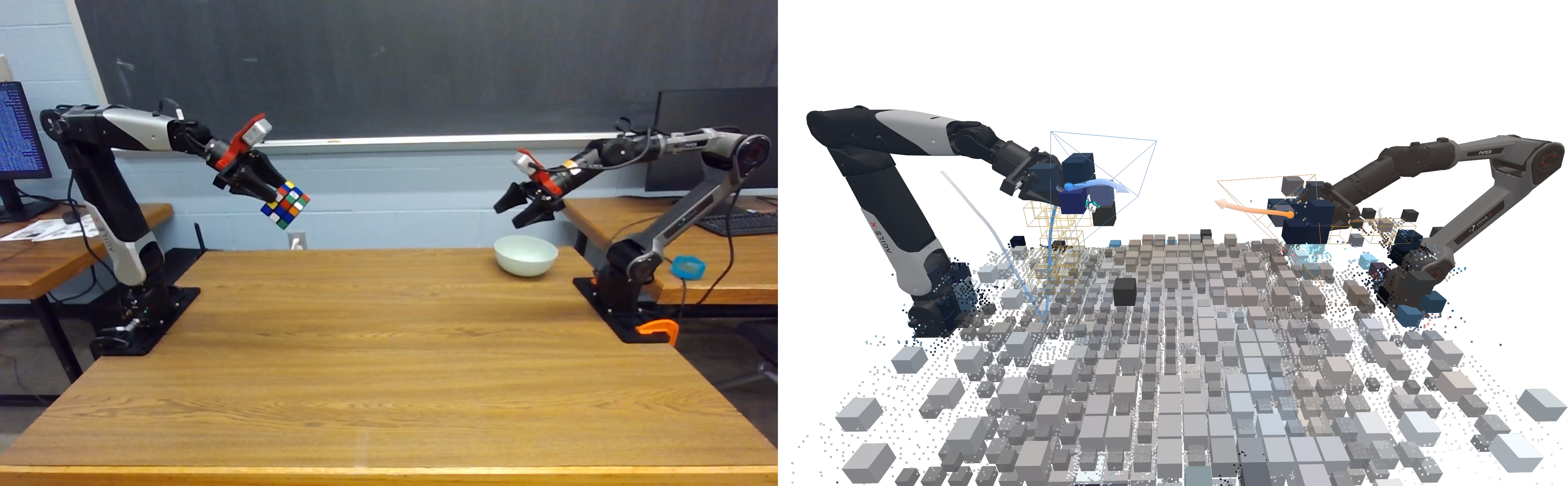}
  \caption{Real-robot demonstration and corresponding 3D token visualization. Left: two physical robot arms in the workspace. Right: the corresponding 3D scene with robot models and spatially positioned visual tokens.}
  \label{fig:real_visualization}
\end{figure}

\textbf{Tasks and Demonstrations.}
We evaluate on eight tasks from RoboFactory~\cite{robofactory}, which comprise four two-arm tasks, two three-arm tasks, and two four-arm tasks and cover object handovers, stacking, coordinated manipulation, and multi-stage delivery (Fig.~\ref{fig:robofactory}).
For each task, we collect 150 demonstrations from RoboFactory's scripted motion planner and train a separate policy for the main experiment.
We additionally evaluate a single policy trained on pooled demonstrations from multiple tasks in Sec.~\ref{sec:exp_extended}.

\textbf{Real-Robot Demonstration.}
We present a real-robot demonstration of \emph{NetVLA} with two physical robot arms and the corresponding 3D token visualization (Fig.~\ref{fig:real_visualization}).
The left panel shows the physical workspace and robot configurations, while the right panel renders the corresponding robot models together with spatially positioned 3D visual tokens.
The visual tokens associate scene features with 3D locations in a common coordinate frame, which provides a spatially structured representation of the observed workspace for shared reasoning.

\textbf{Baselines.}
We compare \emph{NetVLA} with DP3~\cite{dp3}, $\pi_0$~\cite{pi0}, and $\pi_{0.5}$~\cite{pi05}.
All methods use the same demonstration data and wrist-camera settings, without fixed external cameras.
DP3 receives merged point clouds from the wrist depth cameras, whereas $\pi_0$ and $\pi_{0.5}$ receive wrist RGB images from all participating robots.
Each method retains its respective training recipe.

\textbf{Training.}
We train \emph{NetVLA} according to the three-stage procedure in Sec.~\ref{sec:training} with 10k steps of fusion pretraining, 3k steps of backbone alignment, and 10k steps of joint training, and extend the joint-training stage to 20k steps for the four-arm tasks.
The $\pi_0$ and $\pi_{0.5}$ baselines are fine-tuned for 10k steps, or 20k steps for the four-arm tasks.
DP3 is trained for 150 epochs.

\textbf{Evaluation Metric.}
We evaluate each policy over 200 episodes per task and report success rate under the benchmark success criteria as the primary metric.
The episode limits are 500 control steps for the two-arm tasks, 800 for the three-arm tasks and Take Photo, and 1500 for Long Pipeline Delivery.

\subsection{Multi-Robot Task Performance}
\label{sec:exp_performance}

\begin{table}[t]
  \centering
    \caption{Success rates (\%) over 200 evaluation episodes per policy per task.}
  \label{tab:netvla_main}
  \footnotesize
  \setlength{\tabcolsep}{3pt}
  \begin{tabular}{lrrrr}
    \hline
    Task (arms) & DP3 & $\pi_0$ & $\pi_{0.5}$ & NetVLA \\
    \hline
    Pass Shoe (2)
      & 18.5 & 11.5 & 19.0 & \textbf{70.5} \\
    Lift Barrier (2)
      & 94.5 & 86.0 & 93.0 & \textbf{100.0} \\
    Two Robots Stack Cube (2)
      & 54.0 & 46.0 & 77.5 & \textbf{87.5} \\
    Place Food (2)
      & 27.5 & 31.0 & 27.5 & \textbf{78.5} \\
    Camera Alignment (3)
      & 35.5 & 99.0 & \textbf{100.0} & 98.5 \\
    Three Robots Stack Cube (3)
      & 5.5 & 1.0 & 4.5 & \textbf{23.5} \\
    Take Photo (4)
      & 13.0 & \textbf{98.0} & \textbf{98.0} & 90.5 \\
    Long Pipeline Delivery (4)
      & 86.0 & 58.0 & 86.0 & \textbf{98.0} \\
    \hline
    Mean, two-arm tasks
      & 48.6 & 43.6 & 54.3 & \textbf{84.1} \\
    Mean, all tasks
      & 41.8 & 53.8 & 63.2 & \textbf{80.9} \\
    \hline
  \end{tabular}
\end{table}

Table~\ref{tab:netvla_main} shows that \emph{NetVLA} achieves an average success rate of 80.9\% and the highest success rate on six of the eight tasks.
This average exceeds the 63.2\% success rate of the strongest average baseline, $\pi_{0.5}$, by 17.7 percentage points.

The largest improvements occur on Pass Shoe and Place Food, where \emph{NetVLA} achieves 70.5\% and 78.5\% success, compared with 19.0\% and 31.0\% for the strongest baseline on each task.
Both tasks require the receiver to wait during the handover, which makes action execution dependent on collaboration progress even when an individual robot lacks a direct view of the relevant object.
Inspection of failed Pass Shoe episodes reveals unsuccessful shoe grasps by $\pi_0$ and $\pi_{0.5}$.

On the four-arm Long Pipeline Delivery task, \emph{NetVLA} achieves 98.0\% success, compared with 86.0\% for the strongest baselines.
On Three Robots Stack Cube, \emph{NetVLA} achieves 23.5\% success compared with the strongest baseline's 5.5\%, although the low absolute success rate indicates that the task remains challenging.
Performance is near the ceiling on Camera Alignment, where \emph{NetVLA}, $\pi_0$, and $\pi_{0.5}$ achieve 98.5\%, 99.0\%, and 100.0\%, respectively.
On Take Photo, \emph{NetVLA} achieves 90.5\% success, below the 98.0\% achieved by both $\pi_0$ and $\pi_{0.5}$.
Inspection of failed Take Photo episodes reveals button presses outside the task's positional tolerance, which indicates remaining precision errors in action execution.

\subsection{Ablation Studies}
\label{sec:ablation}

We examine the contributions of persistent scene memory, collaboration-phase supervision, and backbone alignment on Pass Shoe.
For each component ablation, we retrain \emph{NetVLA} after removing the specified component.
We also include a local-only expert as a separate reference configuration.
Table~\ref{tab:netvla_ablation} reports success rates over 200 evaluation episodes per variant.

\begin{table}[t]
  \centering
  \caption{Component ablations and the local-only reference policy on Pass Shoe. Success rates are measured over 200 evaluation episodes per variant.}
  \label{tab:netvla_ablation}
  \small
  \setlength{\tabcolsep}{8pt}
  \begin{tabular}{lr}
    \hline
    Variant & Success (\%) \\
    \hline
    NetVLA (full) & \textbf{70.5} \\
    \hline
    \multicolumn{2}{l}{\textit{Component Ablations}} \\
    Without persistent memory & 40.5 \\
    Without phase loss training & 56.0 \\
    Without backbone alignment training & 69.5 \\
    \hline
    \multicolumn{2}{l}{\textit{Reference policy}} \\
    Local-only expert & 65.0 \\
    \hline
  \end{tabular}
\end{table}

\textbf{Persistent Scene.}
We remove persistent scene memory during training and inference, so the shared backbone receives only the fused observations from the current update.
The success rate decreases from 70.5\% to 40.5\%, a reduction of 30.0 percentage points.
This decrease supports the contribution of retained spatial evidence from historical team observations to handover performance when current observations provide incomplete scene coverage.

\textbf{Collaboration Phase Supervision.}
To assess the contribution of collaboration-phase supervision, we remove the auxiliary phase prediction head and loss during Stage~3 joint training, while the common coordination state $g$ remains available to the local experts.
The success rate decreases from 70.5\% to 56.0\%.
The 14.5-percentage-point decrease supports the use of collaboration-phase supervision as a complementary training objective that improves coordinated action generation through the shared representation.

\textbf{Backbone Alignment.}
We omit the separate Stage~2 backbone-alignment procedure, which reduces success from 70.5\% to 69.5\%.
Both configurations retain LoRA adaptation during joint training.
The small observed difference therefore concerns the additional alignment stage on Pass Shoe, rather than the contribution of backbone adaptation throughout training.

\textbf{Local-Only Policy.}
The local-only policy uses local instances of a 3DFA-based action expert with shared learned parameters, each of which receives current wrist RGB-D observations, proprioception, and a learned task embedding.
It uses neither the shared LLM backbone nor persistent scene memory and does not exchange observations between robots.
This policy achieves 65.0\% success, compared with 70.5\% for \emph{NetVLA}.
Because these configurations differ in multiple architectural components and training procedures, the comparison evaluates their overall task performance without isolating the contribution of any single component.

To examine the effect of shared observations on handover timing, we compare the local-only expert with a shared-scene expert that follows the same training recipe and receives observations from both wrists.
On Pass Shoe, we measure the lag between the giver reopening its gripper and the receiver beginning to move, and use the median demonstration lag as the reference for timing error.
The median absolute timing error decreases from 18.5 control steps with local observations alone to 3 control steps with shared observations.
This reduction indicates that access to both robots' observations improves alignment with demonstrated handover timing beyond the information available from an individual wrist view.

\subsection{Communication Volume and Inference Latency}
\label{sec:exp_cost}

We characterize the communication volume and component inference latency associated with the robot-edge architecture of \emph{NetVLA}.
Each robot predicts a 16-step action chunk and executes its first 8 steps at a control frequency of 20\,Hz, which corresponds to a nominal policy-update frequency of 2.5\,Hz in simulated time.
Each update involves one uplink and one downlink message per robot, which carry local visual tokens and geometry to the edge server and return shared reasoning contexts for local action generation.
The reported simulation pauses during inference and obtains a fresh shared-backbone response before generating each new action chunk.

Across the evaluated tasks, uplink message sizes range from 7.800 to 9.008\,Mbit and downlink message sizes range from 1.200 to 4.016\,Mbit per robot per update (Table~\ref{tab:netvla_cost}).
At the nominal update frequency, these sizes imply per-robot data rates of 19.500--22.520\,Mbit/s for the uplink and 3.000--10.040\,Mbit/s for the downlink.
Uplink message sizes remain similar across tasks because each robot transmits an approximately fixed number of spatial tokens, although invalid depth can reduce the transmitted token count.
Downlink message sizes increase with the number of fused scene tokens supplied to the backbone, since each robot receives a corresponding spatial-context token for every fused scene token.

We profile the vision encoder (VE), shared backbone, and action expert (AE) individually on an NVIDIA RTX PRO 6000, with VE and AE latency measured per robot and backbone latency measured per team update.
The action expert has the highest latency among the profiled components on every task, at 81.0--110.0\,ms per robot.
The vision encoder requires 11.4--12.3\,ms per robot, while the shared backbone requires 40.9--80.7\,ms for one forward pass over the team scene.
End-to-end inference latency and inter-machine transmission latency are not measured in this setup.

\begin{table}[t]
  \centering
  \caption{Communication volume and component inference latency, with uplink and downlink message sizes reported per robot per update. Components are profiled individually on an RTX PRO 6000. Vision encoder and action expert latencies are measured per robot, while backbone latency is measured per team update.}
  \label{tab:netvla_cost}
  \footnotesize
  \setlength{\tabcolsep}{2pt}
  \renewcommand{\arraystretch}{1.1}
  \newcommand{\hd}[1]{\begin{tabular}[b]{@{}r@{}}#1\end{tabular}}
  \begin{tabular*}{\columnwidth}{@{\extracolsep{\fill}}lrrrrr@{}}
    \hline
    & \multicolumn{2}{c}{Message (Mbit)}
    & \multicolumn{3}{c@{}}{Component latency (ms)} \\
    \cline{2-3}\cline{4-6}
    \noalign{\vskip 2pt}
    Task (arms)
      & Uplink
      & Downlink
      & \hd{VE}
      & Backbone
      & \hd{AE} \\
    \hline
    Pass Shoe (2)               & 9.008 & 1.976 & 11.9 & 47.1 & 81.6 \\
    Lift Barrier (2)            & 9.008 & 1.200 & 12.3 & 40.9 & 83.9 \\
    Two Robots Stack Cube (2)   & 9.008 & 1.368 & 11.5 & 43.3 & 83.0 \\
    Place Food (2)              & 8.568 & 2.704 & 11.7 & 63.3 & 87.7 \\
    Camera Alignment (3)        & 8.448 & 2.120 & 11.4 & 49.5 & 81.0 \\
    Three Robots Stack Cube (3) & 9.008 & 3.456 & 11.5 & 68.3 & 96.6 \\
    Take Photo (4)              & 7.800 & 3.376 & 11.4 & 70.2 & 89.4 \\
    Long Pipeline Delivery (4)  & 9.008 & 4.016 & 11.5 & 80.7 & 110.0 \\
    \hline
    \multicolumn{3}{@{}l}{\textbf{Average}}
      & \textbf{11.7} & \textbf{57.9} & \textbf{89.1} \\
    \hline
  \end{tabular*}
\end{table}

\subsection{Multi-Task Evaluation}
\label{sec:exp_extended}

We evaluate multi-task training with a single \emph{NetVLA} model trained on pooled demonstrations from the four two-arm tasks.
The three stages use 40k, 12k, and 40k training steps, respectively, which are four times the corresponding single-task step budgets.
We train a multi-task $\pi_{0.5}$ baseline for 40k steps.
Both models sample from the pooled task data and are evaluated over 200 episodes per task.

Multi-task \emph{NetVLA} achieves a mean success rate of 63.0\%, compared with 56.3\% for multi-task $\pi_{0.5}$.
However, its mean success remains below the 84.1\% achieved by separately trained \emph{NetVLA} policies on the same four tasks.
The largest decrease occurs on Two Robots Stack Cube, where success declines from 87.5\% to 39.0\%.
These results show that a single model can execute all four trained tasks, although the current multi-task training procedure does not preserve the performance of the task-specific policies.

\section{Conclusion}
We presented \emph{NetVLA}, a networked VLA architecture that connects shared team reasoning with robot-specific local action generation for coordinated multi-robot manipulation under partial observations.
We integrated persistent 3D scene memory, common and robot-specific contexts, and local action experts through a three-stage training procedure with collaboration-phase supervision.
Experiments on eight simulated tasks in RoboFactory achieved 80.9\% mean success, a 17.7-point improvement over $\pi_{0.5}$.
Moreover, the ablations indicate that retaining spatial evidence across time and explicitly supervising collaboration progress both improve the effectiveness of shared contexts for guiding individual robot actions.

\bibliographystyle{IEEEtran}
\bibliography{references}
\appendices

\section{Implementation Details}
\label{app:impl}

\textbf{Spatial Token Construction.}
Each wrist camera captures $320 \times 240$ RGB-D frames at $20$\,Hz with a $90^\circ$ field of view.
We resize the RGB image to $224 \times 224$ pixels and concatenate the patch features from the frozen DINOv2 and SigLIP encoders in OpenVLA-OFT~\cite{oft}, yielding a $16 \times 16$ grid of $2{,}176$-dimensional features.
To locate each patch in 3D, we backproject its center using the median valid depth in the corresponding $20 \times 15$ region of the original depth image.
We retain finite depths strictly between $2$ and $300$\,cm and discard patches whose valid-pixel fraction $\eta$ falls below $0.05$.
For each remaining patch, we compute the positional confidence as $\kappa=\eta\,\sigma(1-\nu/s_d)$, where $\sigma$ is the logistic sigmoid, $\nu$ is the variance of the valid depths, and $s_d=10\,\mathrm{cm}^2$.
We select up to $256$ spatial tokens per camera by 3D farthest-point sampling, starting from the first valid patch in raster order.

\textbf{Persistent Scene Memory.}
The server partitions the world frame into $4$\,cm voxels.
For each voxel, it stores a record of the most recent 3D spatial token with initial confidence $\kappa_0 \geq 0.5$, and each record contains the original patch feature, its world position, the camera center, $\kappa_0$, and the timestamp.
For each stored 3D point within a wrist camera's field of view, the server compares its depth in the camera frame with the measured depths in a $3 \times 3$ window around the corresponding pixel of the $4\times$ down-sampled ($80 \times 60$) depth image, and clears the record if every depth in the window is valid and exceeds the point's depth by more than $3$\,cm.
It also clears records within $10$\,cm of the segment between consecutive measured end-effector positions.

At each policy update, the server uses current spatial tokens in the voxels they occupy and retrieves historical records from the remaining voxels.
Historical confidence decays with a half-life of $5$\,s.
Among records whose decayed confidence is at least $0.1$, the server selects up to $B_m$ with the highest confidence and fuses them with the current tokens to form the shared persistent scene memory $\mathcal{M}_t$.
Thus, $B_m$ bounds the historical contribution to each update, while the current wrist views determine how many additional voxels enter the backbone.

\textbf{Shared Backbone.}
We initialize the backbone's $4{,}096$-dimensional language model and visual projector from OpenVLA-OFT, fine-tune the projector, and adapt the language model with rank-$32$ LoRA ($\alpha=16$, zero dropout).
Each scene token embedding sums the projected feature with a $16$-frequency Fourier encoding of its world position, a learned source-count embedding, and MLP embeddings of its age and confidence.
The two-robot server has approximately $168$ million trainable parameters.
From the backbone hidden states, the server produces the team coordination state $g$ and instruction contexts $\tilde{\ell}$ shared by all robots, together with a robot-specific scene context $c_i$ for each recipient.
The state and context tokens each have width $256$.

\textbf{Per-Robot Action Expert.}
Robot $i$ combines the backbone outputs $g$, $\tilde{\ell}$, and $c_i$ with its local spatial tokens $u_i$ and proprioceptive state $q_i$.
The local tokens describe the robot's current wrist view, while $q_i$ contains its end-effector position, 6D rotation representation, and normalized gripper opening.
Robot $i$ also labels each token in $c_i$ as \emph{seen}, \emph{occluded}, or \emph{out-of-view} and adds a learned embedding of this label to the token.
A token is seen if $s_{i,v}=1$ or if its depth in the robot's camera frame is at most $3$\,cm beyond the median valid depth in a $5 \times 5$ window around its projection in the current depth image, occluded if it lies farther, and out-of-view if it projects outside the image or the window contains no valid depth.
Conditioned on these inputs, a 3D FlowMatch Actor denoiser~\cite{3dfa} with hidden width $912$ and $16$ attention heads predicts a $16$-step action chunk.
Each robot runs the denoiser locally, and all robots share its $208$ million trainable parameters.

\textbf{Action Generation and Execution.}
We express all $16$ target poses in an action chunk relative to the end-effector pose at image capture.
For step $k$, the normalized position target is $(\mathbf{p}_k^{\mathrm{target}}-\mathbf{p}_{\mathrm{cur}})/(10\,\mathrm{cm})$, where both positions are expressed in the robot's base frame.

During training, we sample the flow time as $\tau=\sigma(\xi)$, where $\xi\sim\mathcal{N}(0,1.5^2)$.
At inference, the action expert integrates the pose velocity from $\tau=1$ to $0$ in five uniform Euler steps.
The final denoiser evaluation at $\tau=0.2$ also yields a continuous gripper command in $[-1,1]$ for each step of the chunk.
Before execution, we retain commands in $[-0.8,0.8]$, set values below $-0.8$ to $-1$ (full closure), and set values above $0.8$ to $1$ (full opening).
Each robot then executes the first eight steps at $20$\,Hz before replanning, giving an update period of $0.4$\,s.

\section{Training Configurations}
\label{app:training}

\textbf{Training Samples.}
We compute teacher end-effector targets from the recorded joint commands using forward kinematics.
Since one robot may wait while another moves, we select training timesteps separately for each robot.
A transition is idle when the target position changes by less than $0.1$\,cm and the gripper command changes by less than $0.05$.
Within each idle interval, we retain every eighth step and the final $16$ steps to preserve the transition back to motion.
Each retained timestep anchors a $16$-step action chunk on the original control timeline.
We exclude chunks containing out-of-limit joint commands and idle intervals whose first and last target positions differ by more than $2$\,cm.
At each valid timestep retained for at least one robot, we form a team--timestep sample containing inputs from all robots.
A per-robot mask specifies which robots contribute action targets to the loss at that timestep.

\textbf{Three-Stage Training.}
Stage~1 trains scene fusion and an auxiliary action expert for $10{,}000$ updates using batches of $32$ robot--timestep samples.
We transfer only the fusion weights to Stage~2, where a direct action prediction head supervises backbone alignment for $3{,}000$ updates.
In Stage~3, we reset the optimizer and jointly train the randomly initialized final action expert and the adapted server modules for the task-specific budget in Table~\ref{tab:app_tasks}.
Stages~2 and~3 use an effective batch size of $16$ team--timestep samples.
For multi-task training, we sample uniformly from the retained examples pooled across the four two-arm tasks and use $40{,}000$, $12{,}000$, and $40{,}000$ updates for the three stages, respectively, with $B_m=900$.

\textbf{Optimization and Supervision.}
All stages use AdamW with a base learning rate of $10^{-4}$, weight decay of $0.05$, $\beta=(0.9,0.95)$, bfloat16 mixed precision, and global gradient-norm clipping at $1.0$.
The learning-rate schedule combines cosine decay to one tenth of the base rate with a linear warm-up of $500$ updates in Stage~1 and $200$ updates in Stages~2 and~3.
Both action objectives use mean $L_1$ losses for the position and rotation components, weighted by $30$ and $10$, respectively, and a unit-weighted smooth $L_1$ loss for the gripper command.
In team batches, the expert action loss $\mathcal{L}_{\mathrm{act}}$ averages over retained samples within each robot before averaging across robots.
The backbone action loss $\mathcal{L}_B$ averages over all retained sample--robot pairs and enters the Stage~3 objective with weight $\lambda_e=0.3$.
During joint training, the phase head uses the team coordination state $g$ to predict the \texttt{close}, \texttt{release}, and \texttt{go} labels for each robot.
For robot $i$, \texttt{close} is $1$ while a teammate's gripper command is negative, \texttt{release} becomes $1$ at that teammate's first nonnegative command after its first negative command and stays $1$ thereafter, and \texttt{go} is $1$ if any of robot $i$'s next $16$ transitions changes its target position by more than $0.1$\,cm or its gripper command by more than $0.05$.
We average its binary cross-entropy over team samples, robots, and labels and weight the resulting phase loss $\mathcal{L}_{\mathrm{phase}}$ by $\lambda_p=0.1$.

On one RTX PRO 6000 GPU, the three NetVLA stages together take $10.2$--$25.5$\,h per two- or three-arm task and $49.0$--$55.8$\,h per four-arm task, compared with $11.7$--$15.4$\,h and $37.2$--$38.4$\,h for $\pi_{0.5}$ and $0.5$--$3.6$\,h for DP3.

\section{Task Suite and Evaluation Protocols}
\label{app:protocol}

\textbf{Task Configurations.}
We use $150$ demonstrations per RoboFactory task~\cite{robofactory}.
Table~\ref{tab:app_tasks} gives the episode limit in control steps, the maximum number of historical voxels retrieved per update, and the Stage~3 training budget for each single-task policy.

\begin{table}[t]
    \centering
    \caption{Single-task training and evaluation configurations.
    $B_m$ is the historical voxel cap per policy update.}
    \label{tab:app_tasks}
    \footnotesize
    \setlength{\tabcolsep}{3pt}
    \renewcommand{\arraystretch}{1.1}
    \begin{tabular*}{\columnwidth}{@{\extracolsep{\fill}}lrrrr@{}}
        \hline
        Task & Arms & \shortstack[r]{Episode limit} & $B_m$
             & \shortstack[r]{Stage~3 updates} \\
        \hline
        Pass Shoe               & 2 &   500 & 384 & 10k \\
        Lift Barrier            & 2 &   500 & 256 & 10k \\
        Two Robots Stack Cube   & 2 &   500 & 256 & 10k \\
        Place Food              & 2 &   500 & 900 & 10k \\
        Camera Alignment        & 3 &   800 & 384 & 10k \\
        Three Robots Stack Cube & 3 &   800 & 384 & 10k \\
        Take Photo              & 4 &   800 & 384 & 20k \\
        Long Pipeline Delivery  & 4 &  1500 & 512 & 20k \\
        \hline
    \end{tabular*}
\end{table}

\textbf{Task Success.}
For each task, we evaluate all policies on the same $100$ held-out environment seeds ($1000$--$1099$), with two rollouts per policy per seed.
We report the percentage of the resulting $200$ episodes in which the policy meets the RoboFactory success criterion within the episode limit in Table~\ref{tab:app_tasks}.

\textbf{Coordination Timing.}
On Pass Shoe, we measure the lag from the giver reopening its gripper to the receiver beginning to move.
We identify reopening as the first nonnegative gripper command after at least eight consecutive negative commands, and motion onset as the first step at which the receiver's end effector has moved more than $2$\,cm from its initial position.
Applying these definitions to the demonstrations gives a reference median lag.
For each evaluation episode containing both events, we compute the absolute difference between its lag and this reference, regardless of task success.
The reported timing error is the median of these differences in control steps.

\textbf{Communication and Latency.}
Each robot sends one uplink message and receives one downlink message per policy update.
We measure serialized message sizes over the $100$ first-rollout episodes, including payloads and custom headers and counting the instruction contexts once per recipient.
Multiplying the mean message size in Mbit per robot per update by the $2.5$\,Hz replanning frequency gives the nominal data rate in Mbit/s per robot.
We profile the vision encoder, shared backbone, and action expert individually on one NVIDIA RTX PRO 6000 GPU.
Since the backbone serves the entire team in one forward pass, we report its latency per team update and the vision encoder and action expert latencies per robot.
These component timings exclude inter-machine transmission.

\end{document}